%% file: paper_template.tex
\documentclass[conference]{IEEEtran}
\IEEEoverridecommandlockouts
\usepackage{times}
\usepackage{amsmath,amssymb}
\usepackage{array,booktabs}
\usepackage{graphicx}
\usepackage[table]{xcolor}

\usepackage[numbers]{natbib}
\usepackage{multicol}
\usepackage[bookmarks=true]{hyperref}

\hypersetup{
  pdftitle={TATE: Teleoperation-Anchored Transformation of Egocentric Data for Robot Learning},
  pdfauthor={Le Xu, Mingqi Yuan, Jiayu Chen}
}

\begin{document}

% paper title
\title{TATE: Teleoperation-Anchored Transformation of Egocentric Data for Robot Learning}

\author{
  \authorblockN{Le Xu$^{1,2}$ \qquad Mingqi Yuan$^{1,2,\dagger}$ \qquad Jiayu Chen$^{1,2,*}$}
  \authorblockA{$^{1}$The University of Hong Kong \qquad $^{2}$INFIFORCE}%
  \thanks{$^{\dagger}$Project leader.}%
  \thanks{$^{*}$Corresponding author: \href{mailto:jiayuc@hku.hk}{\texttt{jiayuc@hku.hk}}.}%
}

\maketitle

\begin{abstract}
% Post-training robot policies requires costly demonstrations 
% specific to each embodiment. Egocentric human videos offer 
% a scalable alternative, but reconstruction errors and 
% differences in embodiment and workspace limit their direct 
% use as robot action supervision. We introduce TATE (Teleoperation-Anchored 
% Transformation of Egocentric Data), which uses a small set of 
% unpaired target-robot demonstrations to transform gripper 
% trajectories reconstructed from monocular RGB videos. TATE 
% adapts scene-dependent motion and residual trajectory variation 
% using target-robot statistics while retaining the original RGB 
% observations. By reusing the robot demonstrations already 
% collected for policy post-training, TATE enables the same human 
% recordings to support different robot embodiments without 
% additional calibration data. Across four manipulation tasks on ARX X5 and PiPER-X, 
% replacing 80\% of robot training demonstrations with 
% transformed ego data yields mean success rates within 
% eight percentage points of the 100-robot-demonstration baselines.
% At fixed robot-data budgets, transformed ego data improve mean 
% policy success, whereas untransformed ego data degrade it. 
% These results demonstrate the potential of cross-embodiment 
% ego data reuse for data-efficient robot policy post-training.

Egocentric human videos offer a scalable source of manipulation demonstrations, providing rich visual observations and embodiment-agnostic action supervision at low collection costs. Pioneering efforts have applied large-scale egocentric data to pre-training and functional retargeting, yet they often rely on specialized capture or tracking equipment, whereas low-cost monocular RGB recordings suffer from reconstruction errors and embodiment or workspace mismatches. Meanwhile, leveraging egocentric data for embodiment-specific policy post-training remains largely underexplored. To address these gaps, we propose TATE (Teleoperation-Anchored Transformation of Egocentric Data), which anchors reconstructed monocular gripper trajectories to a small set of unpaired target-robot demonstrations while preserving the original visual observations. Across four manipulation tasks, we use the same 20 teleoperated demonstrations per task and platform to fit the transformation and fine-tune the policy. Adding 80 TATE-transformed egocentric demonstrations raises mean success from 46.25\% to 68.13\% on ARX X5 and from 65.63\% to 83.13\% on PiPER-X. With 80\% fewer robot demonstrations, mean success remains within seven percentage points of that achieved with 100 teleoperated demonstrations on each platform.
Code is available at \href{https://github.com/Agentic-Intelligence-Lab/TATE}{https://github.com/\allowbreak Agentic-Intelligence-Lab/TATE}.

\end{abstract}

\IEEEpeerreviewmaketitle

\input{sections/introduction}

\input{sections/related_work}

% Related Work is deferred. Necessary definitions are introduced in Methodology.
\input{sections/methodology}

\input{sections/experiments.tex}

\input{sections/conclusion}

% Conclusion and Appendix will be drafted separately.

%% Use plainnat to work nicely with natbib. 

\bibliographystyle{plainnat}
\bibliography{references}

\end{document}

%% file: sections/introduction.tex
\section{Introduction}
\label{sec:introduction}

% P1 | Motivation: Scalable human data for robot policy post-training.

%  Learning manipulation policies that generalize across tasks and environments depends on the scale and diversity of the training data~\citep{pi05}. Collecting robot demonstrations through teleoperation is costly and embodiment-specific, creating a persistent data bottleneck even in policy post-training. Egocentric human videos provide manipulation demonstrations that can be collected independently of the target robot~\citep{egodex,egoscale}, presenting an opportunity to reduce robot data requirements across embodiments. 

Embodied manipulation models have demonstrated impressive 
capabilities across diverse tasks. However, these advances 
rely heavily on proprietary, embodiment-specific robot 
demonstrations collected through costly teleoperation, 
limiting data scalability across tasks and embodiments. 
Egocentric human videos offer a scalable alternative, 
capturing natural hand--object interactions at low cost 
without target robot hardware. Beyond providing 
rich visual observations, they capture aligned human hand 
motions, offering embodiment-agnostic action supervision 
that can reduce reliance on real-robot data.

Recent work has leveraged egocentric data for learning 
motion priors~\citep{mimicplay}, human--robot 
co-training~\citep{egomimic,egobridge}, and functional 
retargeting~\citep{ego2robot,egoengine}. 
For instance, EgoMimic~\citep{egomimic} aligns human 
and robot observations and actions for co-training, 
whereas EgoEngine~\citep{egoengine} synthesizes robot 
demonstrations through digital twin reconstruction. 
However, these approaches often rely on specialized 
tracking hardware, dedicated collection setups, or complex 
retargeting pipelines, limiting scalability. Deriving 
robot-compatible action supervision from low-cost monocular 
RGB videos remains challenging: hand reconstruction 
suffers from depth ambiguity and occlusions~
\citep{wilor,s2dhand,egoforce}, while even accurately 
reconstructed human motions may diverge from target-robot 
motion distributions due to embodiment and workspace 
differences~\citep{ego2robot,egoengine}.
This raises our central research question:
\emph{To what extent can low-cost monocular egocentric videos
replace or supplement teleoperated demonstrations when
fine-tuning a policy for a specific robot?}

% \textcolor{blue}{
% Recent work has explored learning motion priors from egocentric human data via imitation learning \cite{mimicplay}, co-training \cite{egomimic,egobridge}, and functional retargeting \cite{ego2robot,egoengine}. For instance, EgoMimic \cite{egomimic} aligns human hand and robot observations and actions across domains to co-train a unified visuomotor policy with robot demonstrations, whereas EgoEngine converts human video into high-fidelity robot demonstrations through digital twin reconstruction. However, existing approaches often rely on specialized tracking hardware, dedicated data-collection setups, or robot-specific retargeting procedures, making it challenging to derive effective robot action supervision from low-cost egocentric videos. Monocular RGB-based hand reconstruction suffers from spatial inaccuracies due to depth ambiguity and occlusions, and even well-estimated human motions often diverge from a target robot's motion distribution due to differences in embodiment and workspace. 
% }

\begin{figure}[!t]
  \centering
  % Replace this blank box with the final single-column teaser image.
  \centering
  \includegraphics[width=\columnwidth]{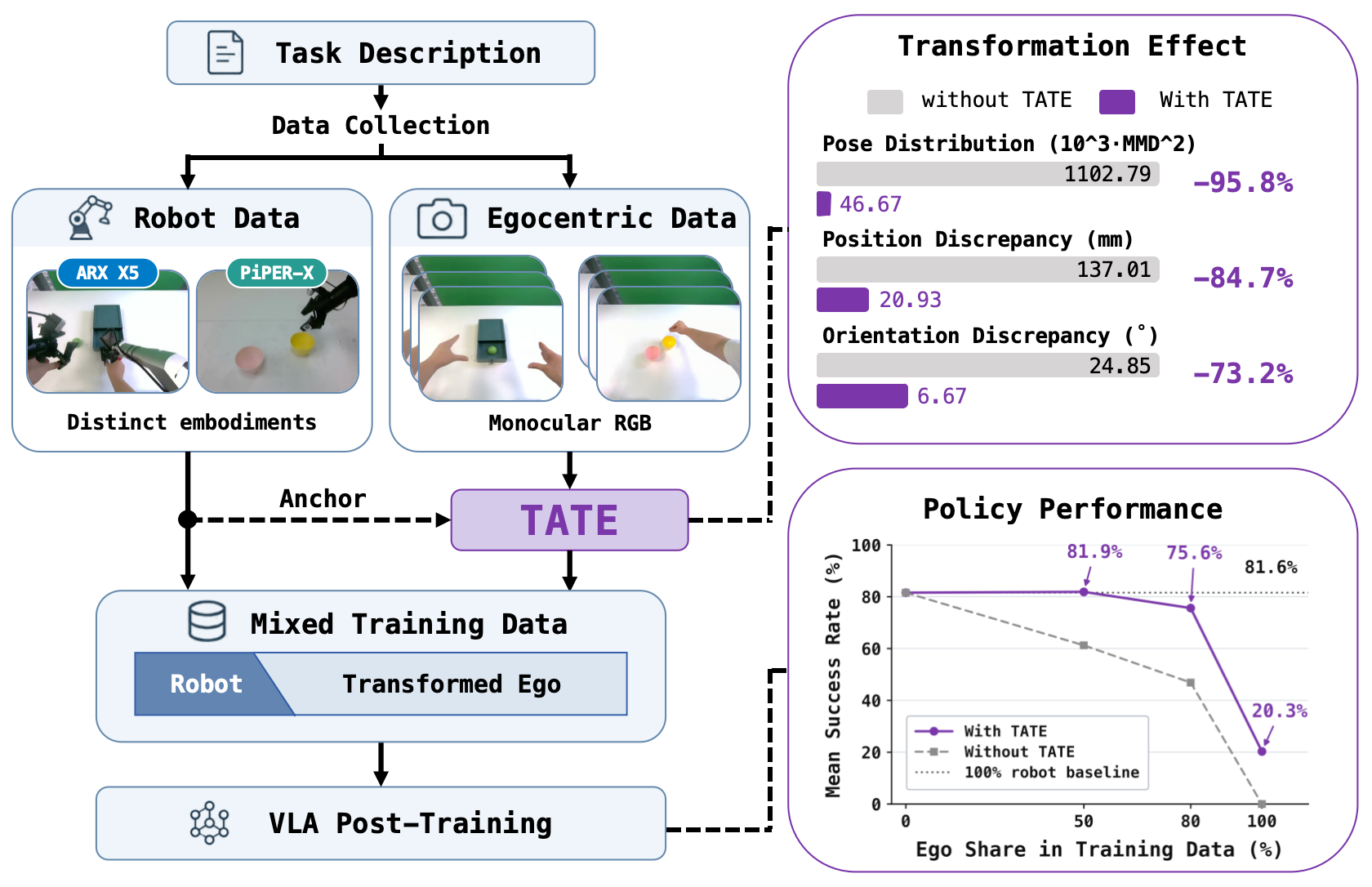}
  \caption{
\textbf{Overview of TATE.}
TATE leverages limited target-robot demonstrations as motion anchors to transform trajectories reconstructed from monocular egocentric videos for mixed-data VLA post-training. TATE substantially reduces trajectory discrepancies, enabling transformed egocentric data to replace a large proportion of robot training demonstrations with limited performance degradation. In contrast, incorporating untransformed egocentric data leads to substantially lower policy success.
}
\label{fig:teaser}
\end{figure}

% P3 | Method: Teleoperation-anchored transformation and data reuse.
% To address this challenge, we propose \textbf{TATE} 
% (Teleoperation-Anchored Transformation of Egocentric Data), 
% a data transformation method for robot policy post-training (Fig.~\ref{fig:teaser}).
% Our key insight is that the limited teleoperated demonstrations 
% already collected for policy training can also serve as motion 
% references for adapting human trajectories to the target robot. 
% TATE decomposes reconstructed gripper trajectories into 
% scene-dependent motion and residual variation, transforming 
% both using target-robot statistics while retaining the original 
% RGB observations. By fitting a separate transformation using 
% unpaired demonstrations from each target robot, TATE enables 
% the same human recordings to be reused across embodiments 
% without additional ego data collection or dedicated robot 
% calibration demonstrations.

To address this question, we propose \textbf{TATE} (\textbf{T}eleoperation-\textbf{A}nchored \textbf{T}ransformation of \textbf{E}gocentric Data). Our key insight is that the limited teleoperated demonstrations already collected for post-training can also serve as motion references for adapting egocentric trajectories to the target robot. To our knowledge, we are the first to use low-cost monocular egocentric videos for robot policy post-training by fitting a trajectory transformation to unpaired demonstrations from each target robot and reusing the same human recordings across embodiments. Our contributions are threefold:

% \textcolor{blue}{
% Beyond data conversion, most existing efforts ({\em e.g.}, EgoScale \cite{egoscale}) focus on leveraging egocentric data for large-scale pre-training, whereas post-training tailored to a specific target embodiment remains underexplored. To bridge this gap, we propose \textbf{TATE} (\textbf{T}eleoperation-\textbf{A}nchored \textbf{T}ransformation of \textbf{E}gocentric Data) to investigate post-training manipulation policies with transformed egocentric data across target embodiments. Our contributions are threefold: 
\begin{itemize}
  %   \item We propose \textbf{TATE}, a data transformation method for robot policy post-training anchored on a small set of unpaired target-robot demonstrations. By decomposing reconstructed monocular gripper trajectories into scene-dependent motion and residual variation while retaining the original visual observations, TATE adapts human trajectories into target-compatible action supervision without requiring paired episodes or specialized tracking hardware.
  % \item We conduct a comprehensive study of egocentric data for policy post-training and trajectory alignment, examining demonstration substitution ratios, gains under limited robot-data budgets, pose-distribution discrepancies ($\text{MMD}^2$), and matched-trajectory errors (DTW). Our results show that TATE-transformed ego data consistently improve or preserve performance, whereas untransformed ego data degrade policy success.
  % \item We validate TATE through real-robot experiments across four single-arm and bimanual manipulation tasks on both ARX X5 and PiPER-X, demonstrating that the same human recordings can be reused across distinct robot embodiments using only a few target-robot demonstrations per task and platform.
  \item We propose TATE, a data transformation method for robot policy post-training. TATE decomposes gripper trajectories reconstructed from monocular RGB videos into scene-dependent motion and residual variation, adapting both using a small set of target-robot demonstrations to provide target-compatible action supervision while preserving the original visual observations, without requiring specialized tracking hardware.
  
  % \item We systematically investigate the utility of egocentric data for policy post-training under varying robot-data budgets. Our results demonstrate that TATE substantially reduces reliance on real-robot demonstrations by enabling transformed egocentric data to replace a large proportion of robot training demonstrations with limited performance degradation. Furthermore, at fixed robot-data budgets, transformed egocentric data improve performance, whereas untransformed egocentric data degrade it.

  \item We systematically investigate egocentric data for 
policy post-training under varying robot-data budgets, 
demonstrating that TATE reduces reliance on robot 
demonstrations by replacing a large proportion of them with 
limited performance degradation. At fixed robot-data 
budgets, transformed egocentric data improve performance, 
whereas untransformed data degrade it.
  
  % \item We demonstrate cross-embodiment reuse of shared egocentric data across diverse single-arm and bimanual manipulation tasks on two robot embodiments. TATE substantially reduces human–robot trajectory discrepancies and enables the same egocentric recordings to support policy post-training across embodiments.
  \item We demonstrate cross-embodiment reuse of shared 
egocentric data across diverse single-arm and bimanual 
manipulation tasks on two robot platforms, substantially 
reducing human--robot trajectory discrepancies and 
enabling effective policy post-training across embodiments.
  
\end{itemize}

% Contributions: Method, cross-embodiment reuse, and data efficiency.
% Our contributions are threefold:
% \begin{itemize}
%   \item We introduce TATE, a data-efficient method that 
%   transforms gripper trajectories reconstructed from monocular 
%   human videos into target-robot action supervision using 
%   a small set of unpaired robot demonstrations.

%   \item Across four manipulation tasks on ARX X5 and PiPER-X, 
%   we demonstrate cross-embodiment reuse of the same ego 
%   recordings, substantially reducing pose-distribution 
%   discrepancies and enabling successful policy learning 
%   on both robots.

%   \item Using only 20 robot demonstrations per task and 
%   platform, we replace 80\% of robot training demonstrations 
%   with TATE-transformed ego data while maintaining mean 
%   success rates within eight percentage points of the 
%   100-robot baselines. At fixed robot-data budgets, adding 
%   transformed ego data improves mean policy success, 
%   whereas adding untransformed ego data degrades it.
% \end{itemize}

%% file: sections/related_work.tex
\section{Related Work}
\label{sec:related_works}

\subsection{Egocentric Human Data for Robot Learning}

% Egocentric human demonstrations provide a scalable source of
% manipulation data for robot learning~\citep{egodex,egoscale}. Early work
% uses human videos to learn motion priors for imitation
% learning~\citep{mimicplay}. Recent work uses egocentric data to train
% vision-language-action and world-action models~\citep{egovla,egowam,ego4wam}.
% Other approaches co-train policies on human and robot
% demonstrations~\citep{egomimic} or synthesize robot training data through
% action retargeting and visual synthesis~\citep{ego2robot,egoengine}.
% EgoBridge uses optimal transport to align joint feature and action
% distributions during policy learning~\citep{egobridge}. TATE uses
% unpaired teleoperated demonstrations from a target robot to transform
% reconstructed gripper trajectories before policy post-training, retaining
% the original RGB observations.

Egocentric human demonstrations provide a scalable source of manipulation data for robot learning~\citep{egodex,egoscale}. Early work leverages human videos to learn motion priors for imitation learning~\citep{mimicplay}, while recent efforts explore large-scale egocentric data for training vision-language-action and world-action models~\citep{egovla,egowam,ego4wam,atomego}. Other approaches integrate human and robot demonstrations through policy co-training~\citep{egomimic, egobridge} or synthesize robot training data through action retargeting and visual synthesis~\citep{ego2robot,egoengine}. Despite these advances, how effectively low-cost egocentric data can substitute or supplement robot demonstrations during embodiment-specific policy post-training remains less well understood. In this work, we investigate the utility of transformed egocentric data for reducing reliance on robot demonstrations during post-training and enabling data reuse across embodiments.

\subsection{Egocentric Motion Reconstruction and Alignment}

Reliable human motion capture often relies on specialized tracking
systems~\citep{egomimic,egodex,dexcap}. Monocular RGB-based
reconstruction~\citep{wilor} simplifies acquisition but remains sensitive
to depth ambiguity and occlusion~\citep{s2dhand,egoforce}. Differences in
embodiment and workspace can persist even when human motion is
reconstructed ~\citep{ego2robot,egoengine}. Obtaining target-compatible action supervision from low-cost egocentric recordings remains challenging. TATE addresses this challenge by transforming reconstructed human trajectories using robot demonstrations already collected for policy post-training.

% TATE transforms scene-dependent motion and
% residual trajectory variation using the limited demonstrations already
% collected for target-robot policy post-training.

%% file: sections/methodology.tex
\section{Methodology}
\label{sec:method}

\begin{figure*}[t]
  \centering
  \includegraphics[width=\textwidth]{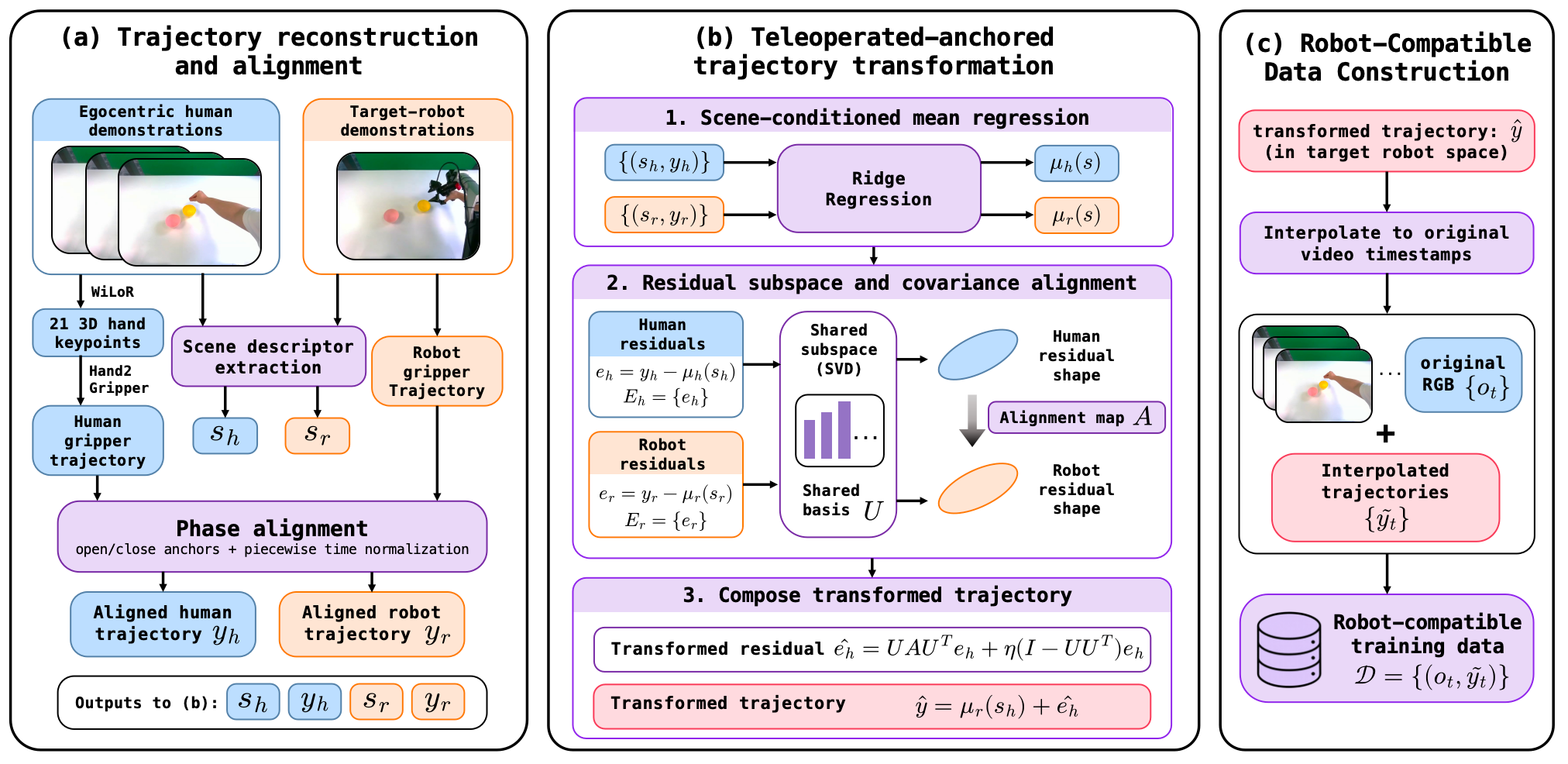}
 \caption{\textbf{TATE pipeline.}
(a) Human gripper trajectories are reconstructed and
aligned with robot demonstrations using scene descriptors
and task phases.
(b) TATE transforms scene-conditioned means and aligns
residual distributions via optimal transport.
(c) Transformed trajectories are interpolated to original
video timestamps and combined with source RGB observations
to construct robot-compatible training data.}
  \label{fig:method_overview}
\end{figure*}

% M1 | Opening: State the source-to-target setup and the transformation idea.

% Overview and problem formulation.

TATE uses unpaired teleoperated demonstrations from a target
robot to transform gripper trajectories reconstructed from
egocentric human videos into action supervision for that robot
(Fig.~\ref{fig:method_overview}). Three steps connect the two
unpaired datasets to policy training.
First, initial layouts and execution speeds vary across
demonstrations. We describe each layout in shared scene
coordinates and sample each pose trajectory at common task
phases (Sec.~\ref{sec:scene_phase}).
Second, even at comparable layouts and phases, reconstructed
motions can differ systematically from robot executions.
We fit a transformation that adapts both the expected motion
for a given layout and the variation around it to the target
robot (Sec.~\ref{sec:conditional_mean}).
Finally, the policy needs an action label for each observation.
We return the transformed poses to the source video timestamps
and combine them with the original images and gripper states
to obtain training samples (Sec.~\ref{sec:data_construction}).

\subsection{Cross-Embodiment Trajectory Alignment}
\label{sec:finger_center}
\label{sec:scene_phase}

\noindent\textbf{Trajectory reconstruction.}
As illustrated in Fig.~\ref{fig:method_overview}(a), we consider human demonstrations recorded by robot $i$'s
head camera and unpaired teleoperated demonstrations of
the same task on target robot $j$.
WiLoR~\citep{wilor} reconstructs 21 3D hand keypoints
from each human RGB frame, which we convert into gripper
poses. The gripper position is the midpoint of the thumb
and index fingertips, and the jaw axis points from the
thumb to the index metacarpophalangeal (MCP) joint.
The forward axis points from the wrist to the center of
the four non-thumb MCP joints, orthogonalized against
the jaw axis. We normalize both axes and complete the
orientation frame via their cross product, maintaining
temporal sign consistency and applying a fixed
hand-to-gripper axis conversion.
Using known camera extrinsics, reconstructed gripper poses
are expressed in robot $i$'s base frame $B_i$, while robot
poses are expressed in the target base frame $B_j$.
Each demonstration comprises a sequence of
$(\mathbf{p}_t,\mathbf{R}_t,g_t)$, denoting position
$\mathbf{p}_t\in\mathbb{R}^3$, orientation
$\mathbf{R}_t\in\mathrm{SO}(3)$, and binary gripper state
$g_t\in\{0,1\}$.
Human gripper states are inferred from the thumb--index
fingertip distance normalized by the wrist-to-middle-MCP
distance.
% We consider human demonstrations recorded by the head camera
% of robot $i$ at its platform and unpaired teleoperated
% demonstrations of the same task collected on a target robot $j$.
% We use WiLoR~\citep{wilor} to reconstruct 21 3D hand keypoints
% from each human RGB frame and convert them into gripper poses.
% The gripper position is defined as the midpoint of the thumb
% and index fingertips. The jaw axis points from the thumb
% metacarpophalangeal (MCP) joint to the index MCP joint.
% The forward axis is derived from the vector from the wrist
% to the center of the four non-thumb MCP joints,
% orthogonalized against the jaw axis. Both axes are normalized,
% and their cross product completes the orientation frame.
% We maintain consistent axis signs over time and apply a
% fixed hand-to-gripper axis conversion.
% Using known camera extrinsics, we express the reconstructed
% gripper poses in robot $i$'s base frame $B_i$, while the
% measured end-effector poses of robot $j$ are expressed in
% its base frame $B_j$. Each demonstration is represented as
% a sequence of $(\mathbf{p}_t,\mathbf{R}_t,g_t)$, where
% $\mathbf{p}_t\in\mathbb{R}^3$,
% $\mathbf{R}_t\in\mathrm{SO}(3)$, and $g_t\in\{0,1\}$
% denote the position, orientation, and binary gripper state,
% respectively. Human gripper states are inferred from
% the thumb--index fingertip distance normalized by the
% wrist-to-middle-MCP distance.

\noindent\textbf{Scene alignment.}
We assume human and robot demonstrations cover the same
range of scene layouts for each task, without requiring
identical layouts or paired episodes.
For each active arm, we specify two text prompts describing
the manipulated object and its placement target.
Our current implementation applies Grounding DINO
Tiny~\citep{liu2023groundingdino} to the first RGB frame of
each human and robot demonstration. For each prompt, we
select the highest-scoring bounding box above the detection
threshold (0.25 by default).
Let $\mathbf{c}_{\mathrm{obj}},\mathbf{c}_{\mathrm{tgt}}
\in\mathbb{R}^2$ denote the centers of the two boxes and
$w,h$ the width and height of the target box in that frame.
We define the normalized scene descriptor as
\begin{equation}
\label{eq:scene_descriptor}
\mathbf{s}=\operatorname{diag}(w,h)^{-1}
\bigl(\mathbf{c}_{\mathrm{obj}}-\mathbf{c}_{\mathrm{tgt}}\bigr).
\end{equation}
Invariant to common image translation and axis-aligned
scaling, this descriptor enables comparison across
workspaces with similar target geometry and camera viewpoints.
Each demonstration supplies its own descriptor and trajectory.
We can therefore fit a separate trajectory model in each domain
and evaluate both at the same scene coordinates without
matching human and robot episodes.
For bimanual tasks, each arm is modeled independently
using its corresponding object and target.

\noindent\textbf{Phase alignment.}
We align position and orientation jointly in time using the
same gripper events for both components of each pose.
For a given task and arm, we assume a common sequence of
gripper closing and opening events across demonstrations.
Let $t_0<\cdots<t_M$ denote the first valid timestamp,
the ordered event timestamps, and the last valid timestamp
of one demonstration. We assign anchor $t_m$ to phase $m$
and interpolate linearly between consecutive anchors:
\begin{equation}
\label{eq:phase}
\phi(t)=m+\frac{t-t_m}{t_{m+1}-t_m},
\qquad t_m\leq t\leq t_{m+1}.
\end{equation}
Thus, corresponding events occur at the same phase even when
the intervals between them differ in duration.
For each point $q_k$ on a common grid of $K$ phases, we
compute a single timestamp $\tau_k=\phi^{-1}(q_k)$ in each
demonstration. At $\tau_k$, we linearly interpolate position
and use spherical linear interpolation for orientation.
The resulting pair $(\mathbf{p}_k,\mathbf{R}_k)$ describes
the gripper at the same instant in the original recording.

\subsection{Teleoperation-Anchored Trajectory Transformation}
\label{sec:conditional_mean}
\label{sec:residual_transport}

\noindent\textbf{Trajectory representation.}
\label{sec:trajectory_representation}
We represent each phase-aligned trajectory by two vectors
$\mathbf{y}^{p},\mathbf{y}^{R}\in\mathbb{R}^{3K}$.
For position, we stack the Cartesian coordinates $\mathbf{p}_k$
in phase order. For orientation, we stack the local rotation
vectors $\boldsymbol{\omega}_k=\operatorname{rotvec}
(\overline{\mathbf{R}}_k^\top\mathbf{R}_k)$ in the same order.
Both domains use the same reference $\overline{\mathbf{R}}_k$,
the chordal mean of the target robot orientations at phase
$q_k$ in the fitting set.
We fit the transformation separately for position and
orientation, using $\mathbf{y}$ below to denote either vector.

% \noindent\textbf{Scene-conditioned trajectory decomposition.}
% Although human and robot demonstrations cover the same range
% of scene layouts, individual trajectories may correspond to
% different initial object configurations. Directly aligning
% their trajectory distributions may therefore confound
% scene-dependent motion with human--robot discrepancies.
% To address this, we decompose each trajectory into a
% scene-conditioned mean and a residual.

% For each domain $d\in\{\mathrm{h},\mathrm{r}\}$ (human or
% target robot), we fit a scene-to-trajectory model using
% ridge regression:
% \begin{equation}
% \label{eq:scene_mean}
% \boldsymbol{\mu}_d(\mathbf{s})
% =\mathbf{B}_d^\top\mathbf{f}_d(\mathbf{s}),
% \end{equation}
% where $\mathbf{f}_d(\mathbf{s})\in\mathbb{R}^3$ consists of
% a constant and the two scene coordinates standardized
% within domain $d$, and
% $\mathbf{B}_d\in\mathbb{R}^{3\times3K}$ denotes the
% regression coefficients. This low-dimensional scene
% parameterization facilitates fitting with limited robot
% demonstrations. We define the residual as
% \begin{equation}
% \label{eq:residuals}
% \mathbf{e}_d
% =\mathbf{y}_d-\boldsymbol{\mu}_d(\mathbf{s}),
% \end{equation}
% which captures trajectory variation not explained by the
% scene descriptor. For a given human scene descriptor
% $\mathbf{s}$, the target-robot mean
% $\boldsymbol{\mu}_{\mathrm{r}}(\mathbf{s})$
% provides a nominal trajectory for the corresponding
% layout in robot $j$'s workspace.

\noindent\textbf{Scene-conditioned trajectory decomposition.}
Directly aligning unpaired trajectory distributions may
confound scene-dependent motion with human--robot
discrepancies. We therefore decompose each trajectory into
a scene-conditioned mean and a residual (Fig.~\ref{fig:method_overview}(b)). For each domain
$d\in\{\mathrm{h},\mathrm{r}\}$,
we fit a scene-to-trajectory model using ridge regression:
\begin{equation}
\label{eq:scene_mean}
\boldsymbol{\mu}_d(\mathbf{s})
=\mathbf{B}_d^\top\mathbf{f}_d(\mathbf{s}),\quad
\mathbf{e}_d=\mathbf{y}_d-\boldsymbol{\mu}_d(\mathbf{s}).
\end{equation}
Here, $\mathbf{f}_d(\mathbf{s})\in\mathbb{R}^3$ contains
a constant and two scene coordinates standardized within
domain $d$, and $\mathbf{B}_d\in\mathbb{R}^{3\times3K}$
denotes the regression coefficients. This low-dimensional
parameterization facilitates fitting with limited robot
demonstrations. The residual $\mathbf{e}_d$ captures
variation unexplained by the scene descriptor, while
$\boldsymbol{\mu}_{\mathrm{r}}(\mathbf{s})$ provides a
nominal robot trajectory for the corresponding human
scene layout.

\noindent\textbf{Residual distribution alignment.}
To adapt demonstration-specific variation with limited
robot data, we align residual distributions in a shared
low-dimensional subspace for reliable covariance estimation.
Let $N_d$ denote the number of demonstrations and
$\mathbf{E}_d\in\mathbb{R}^{N_d\times3K}$ the stacked
residuals in domain $d$. We construct an orthonormal basis
$\mathbf{U}\in\mathbb{R}^{3K\times r}$ from the leading
$r$ right singular vectors of the vertically concatenated
$\mathbf{E}_{\mathrm{h}}/\sqrt{N_{\mathrm{h}}}$ and
$\mathbf{E}_{\mathrm{r}}/\sqrt{N_{\mathrm{r}}}$,
balancing both domains.
We project residuals as
$\mathbf{z}_d=\mathbf{U}^{\top}\mathbf{e}_d$ and estimate
shrinkage-regularized covariances
$\mathbf{C}_{\mathrm{h}}$ and $\mathbf{C}_{\mathrm{r}}$.
Under zero-mean Gaussian residual models, the optimal
transport map aligning covariances while minimizing
expected squared displacement is~\citep{takatsu2011wasserstein}
\begin{equation}
\label{eq:gaussian_transport}
\mathbf{A}_0=\mathbf{C}_{\mathrm{h}}^{-1/2}
\bigl(\mathbf{C}_{\mathrm{h}}^{1/2}
\mathbf{C}_{\mathrm{r}}
\mathbf{C}_{\mathrm{h}}^{1/2}\bigr)^{1/2}
\mathbf{C}_{\mathrm{h}}^{-1/2}.
\end{equation}
We clip the eigenvalues of $\mathbf{A}_0$ to obtain a
bounded map $\mathbf{A}$, avoiding excessive residual
contraction or amplification.

\noindent\textbf{Trajectory transformation.}
For a human trajectory $\mathbf{y}$ in scene $\mathbf{s}$,
we first subtract its predicted motion to obtain
$\mathbf{e}=\mathbf{y}-\boldsymbol{\mu}_{\mathrm{h}}(\mathbf{s})$.
Since $\mathbf{U}$ has orthonormal columns, we can decompose
this residual into its projection onto the shared subspace
and its orthogonal complement:
\begin{equation}
\mathbf{e}=\mathbf{U}\mathbf{z}+\mathbf{e}_{\perp},\quad
\mathbf{z}=\mathbf{U}^{\top}\mathbf{e},\quad
\mathbf{e}_{\perp}=(\mathbf{I}-\mathbf{U}\mathbf{U}^{\top})\mathbf{e}.
\end{equation}
Within the subspace, we transform the coordinates
$\mathbf{z}$ with $\mathbf{A}$ and map them back with
$\mathbf{U}$. Outside it, we lack sufficient data to estimate
a separate transport map, so we retain a fraction
$\eta\in[0,1]$ of $\mathbf{e}_{\perp}$.
Adding these two components to the robot's predicted motion
for the same scene gives
$\widehat{\mathbf{y}}=\boldsymbol{\mu}_{\mathrm{r}}(\mathbf{s})
+\mathbf{U}\mathbf{A}\mathbf{z}+\eta\mathbf{e}_{\perp}$.
Substituting the two residual components yields
\begin{equation}
\label{eq:transformation}
\begin{aligned}
\widehat{\mathbf{y}}
={}&\boldsymbol{\mu}_{\mathrm{r}}(\mathbf{s})
+\mathbf{U}\mathbf{A}\mathbf{U}^{\top}\mathbf{e}\\
&+\eta(\mathbf{I}-\mathbf{U}\mathbf{U}^{\top})\mathbf{e}.
\end{aligned}
\end{equation}

% We recover the transformed gripper poses in robot $j$'s
% base frame $B_j$ from the transformed trajectory vectors.
% At each phase $k$, the orientation is recovered as
% $\widehat{\mathbf{R}}_k=\overline{\mathbf{R}}_k
% \operatorname{Rot}(\widehat{\boldsymbol{\omega}}_k)$,
% where $\operatorname{Rot}$ converts a rotation vector into
% a rotation matrix. We interpolate the transformed poses
% back to the original video timestamps, retaining the source
% RGB observations and gripper states.

% The transformed trajectories provide both end-effector
% states and action supervision, with the next frame's state
% serving as the action label. As illustrated in
% Fig.~\ref{fig:method_overview}c, we combine the transformed
% egocentric demonstrations with the target-robot demonstrations
% used to fit TATE and fine-tune a pretrained policy.
% By fitting a separate transformation for each target robot,
% the same human recordings can be reused across embodiments
% without additional egocentric data collection or dedicated robot
% calibration demonstrations.

\subsection{Robot-Compatible Data Construction}
\label{sec:data_construction}

As illustrated in Fig.~\ref{fig:method_overview}(c),
we recover gripper poses in the target base frame $B_j$,
with orientations reconstructed as
$\widehat{\mathbf{R}}_k=\overline{\mathbf{R}}_k
\operatorname{Rot}(\widehat{\boldsymbol{\omega}}_k)$,
where $\operatorname{Rot}$ maps rotation vectors to
rotation matrices. We interpolate the transformed poses
to the original video timestamps, retaining RGB observations
and gripper states. The resulting trajectories provide
end-effector states and next-frame action labels.
For policy post-training, we combine transformed egocentric
data with the robot demonstrations used to fit TATE.
Fitting a separate transformation for each target robot
enables cross-embodiment reuse of the same egocentric recordings.

%% file: sections/experiments.tex
\section{Experiments}
\label{sec:experiments}

We systematically investigate the utility of egocentric
data for policy post-training through real-robot experiments
on ARX X5 and PiPER-X, addressing four research questions:

\begin{itemize}
  \item \textbf{RQ1: Robot data substitution.}
  To what extent can transformed egocentric data reduce reliance on robot demonstrations during policy post-training?

  \item \textbf{RQ2: Importance of egocentric data transformation.} How does egocentric data affect policy performance with and
without TATE under fixed robot-data budgets?

  \item \textbf{RQ3: Quality of action supervision.}
  To what extent does TATE improve the compatibility of reconstructed egocentric trajectories with target-robot executions?

  \item \textbf{RQ4: Cross-embodiment reuse.}
  Can the same egocentric recordings be effectively reused for policy post-training across different robot embodiments?
\end{itemize}

\subsection{Experimental Setup}
\label{sec:experimental_setup}

\begin{figure}[t]
  \centering
  \includegraphics[width=\columnwidth]{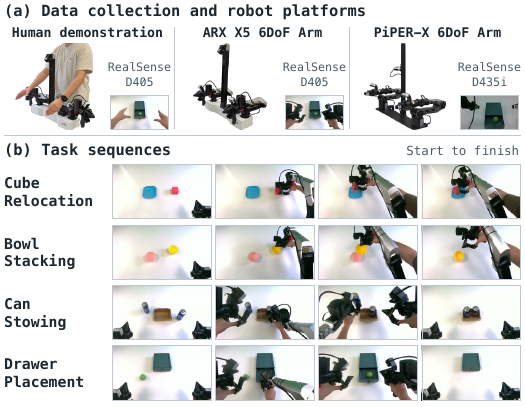}
  % \caption{Experimental setup and tasks. (a) Human demonstration setup and two dual-arm platforms, ARX X5 and PiPER-X, equipped with one head and two wrist cameras (Intel RealSense D405 and D435i, respectively), recording RGB at $640\times480$ and 30\,Hz. The same human recordings are reused for both robots. (b) Task sequences on ARX X5: \textit{Cube Relocation} moves a cube to a target; \textit{Bowl Stacking} stacks one bowl onto another (single-arm); \textit{Can Stowing} places two cans in a storage area; and \textit{Drawer Placement} places an object inside a drawer (bimanual).}
  \caption{Experimental setup and manipulation tasks. (a) Egocentric data collection setup and the two target robot platforms, ARX X5 and PiPER-X. (b) Execution sequences of four manipulation tasks on ARX X5.}
  \label{fig:experiment_tasks}
\end{figure}

\noindent\textbf{Robot platforms.}
We conduct experiments on two robot platforms, ARX X5 and PiPER-X, both equipped with 6-DoF robotic dual-arms (Fig.~\ref{fig:experiment_tasks}a). Each platform is equipped with one head camera and two wrist cameras, recording RGB images at 30\,Hz. Human demonstrations are collected using only the head-camera at the ARX X5 workstation, without specialized tracking equipment. The same human recordings are reused for policy post-training on both robot embodiments.

\noindent\textbf{Task design.}
We evaluate four manipulation tasks covering both single-arm and bimanual manipulation (Fig.~\ref{fig:experiment_tasks}b). The single-arm tasks include \textit{Cube Relocation}, which moves a cube to a plate, and \textit{Bowl Stacking}, which stacks one bowl onto another. The bimanual tasks include \textit{Can Stowing}, which places two cans in a box, and \textit{Drawer Placement}, which opens a drawer, places an object inside, and close it.
For each task, human and robot demonstrations cover the same range of scene layouts, with independently sampled initial configurations.

% \noindent\textbf{Tasks and platforms.}
% We evaluate ARX X5 and PiPER-X on four manipulation tasks (Fig.~\ref{fig:experiment_tasks}). Human demonstrations use only the head-camera RGB stream at the ARX workstation. For each task, human and robot demonstrations cover the same range of scene layouts, with independently sampled initial configurations.

\noindent\textbf{Data collection and policy training.}
For each task, we collect 100 human demonstrations and 100 teleoperated demonstrations per robot. We fit each TATE transformation offline using reconstructed human trajectories and 20 unpaired target-robot demonstrations. We then fine-tune the policy on the subset of robot and egocentric demonstrations specified in Table~\ref{tab:policy_success}. The fitting set is identical to the 20-robot training set and is a subset of the 50-robot training set. We compare robot-only training with mixtures of robot and egocentric demonstrations at different data budgets. Without TATE, egocentric poses reconstructed using WiLoR and Hand2Gripper in the source workspace are used directly for policy training, alongside target-robot demonstrations when available. We fully fine-tune $\pi_{0.5}$~\citep{pi05} for two epochs with one training seed per task, robot, and condition, masking wrist-camera observations for egocentric samples. All variants share the same pretrained model and checkpoint-selection rule.

\begin{table*}[t]
  \centering
  \caption{Policy success rates (\%) on ARX X5 and PiPER-X. Each rate is based on 40 real-robot trials per task, training condition, and platform. Robot and Egocentric give the numbers of demonstrations used for policy fine-tuning. Mean is the unweighted average across the four tasks for each platform. All TATE configurations use 20 robot demonstrations for transformation fitting.}
  \label{tab:policy_success}
  \begingroup
  \small
  \setlength{\tabcolsep}{4pt}
  \renewcommand{\arraystretch}{1.12}
  \begin{tabular*}{\textwidth}{@{\extracolsep{\fill}} ccl rrrrr @{\hspace{1.2em}} rrrrr @{}}
    \toprule
    \multicolumn{2}{c}{Fine-tuning demos} & & \multicolumn{5}{c}{ARX X5} & \multicolumn{5}{c}{PiPER-X} \\
    \cmidrule(lr){1-2}\cmidrule(lr){4-8}\cmidrule(l){9-13}
    Robot & Ego & Ego supervision & Cube & Bowl & Can & Drawer & \textbf{Mean}
                                     & Cube & Bowl & Can & Drawer & \textbf{Mean} \\
    \midrule
    100 & 0 & No ego & 57.5 & 87.5 & 52.5 & 95.0 & 73.13 & 82.5 & 77.5 & 100.0 & 100.0 & 90.00 \\
    \midrule
    50 & 0 & No ego & 57.5 & 82.5 & 60.0 & 90.0 & 72.50 & 57.5 & 55.0 & 70.0 & 82.5 & 66.25 \\
    50 & 50 & Without TATE & 50.0 & 77.5 & 42.5 & 82.5 & 63.13 & 47.5 & 52.5 & 85.0 & 52.5 & 59.38 \\
    50 & 50 & With TATE & 65.0 & 97.5 & 57.5 & 90.0 & 77.50 & 72.5 & 85.0 & 87.5 & 100.0 & 86.25 \\
    \midrule
    20 & 0 & No ego & 47.5 & 52.5 & 15.0 & 70.0 & 46.25 & 52.5 & 62.5 & 67.5 & 80.0 & 65.63 \\
    20 & 80 & Without TATE & 40.0 & 55.0 & 40.0 & 27.5 & 40.63 & 42.5 & 55.0 & 60.0 & 55.0 & 53.13 \\
    20 & 80 & With TATE & 65.0 & 72.5 & 52.5 & 82.5 & 68.13 & 77.5 & 75.0 & 90.0 & 90.0 & 83.13 \\
    \midrule
    0 & 100 & Without TATE & 0.0 & 0.0 & 0.0 & 0.0 & 0.00 & 0.0 & 0.0 & 0.0 & 0.0 & 0.00 \\
    0$^{\dagger}$ & 100 & With TATE & 0.0 & 47.5 & 20.0 & 15.0 & 20.63 & 25.0 & 17.5 & 25.0 & 12.5 & 20.00 \\
    \bottomrule
  \end{tabular*}
  \par\smallskip
  \noindent\parbox{\textwidth}{\footnotesize
  $^{\dagger}$The policy is fine-tuned exclusively on TATE-transformed egocentric demonstrations. Fitting the transformation still requires 20 teleoperated demonstrations per task and target robot.}
  \endgroup
\end{table*}

\subsection{Evaluation Metrics}
\label{sec:evaluation_metrics}

\noindent\textbf{Task success.}
To assess whether the action labels help the policy complete the task on the target robot, we measure closed-loop success. We report success over 40 real-robot trials per task and condition, with initial configurations randomized within the demonstrated range. Mean success is averaged equally across four tasks on each platform.

\noindent\textbf{Pose distribution discrepancy.}
To assess whether transformed trajectories reproduce the distribution of target-robot motions, we need a measure that accommodates unpaired demonstrations. We use squared maximum mean discrepancy (MMD)~\citep{gretton2012kernel} on phase-aligned position and orientation features to compare unpaired egocentric and robot trajectories. For each task and robot, we hold out 60 robot demonstrations and evaluate three transformations fitted on separately sampled sets of 20 remaining robot demonstrations. We report $10^3\mathrm{MMD}^2$, with a Real--Real comparison between disjoint subsets of the holdout as a finite-sample reference.

\noindent\textbf{Trajectory-reference discrepancy.}
Similar pose distributions can conceal differences in the paths followed during individual executions. To quantify how closely each trajectory follows a robot reference under a similar initial layout, we compare positions and orientations along a common temporal alignment. On ARX X5, we evaluate 60 held-out human--robot trajectory pairs per task with matched initial layouts and similar motion patterns, using the same three ARX transformation fits. Position discrepancy is the accumulated Euclidean distance along the dynamic time warping (DTW)~\citep{dtw} path, normalized by the average valid trajectory length in samples. Orientation discrepancy is the mean geodesic angle along that path. Pair correspondences are used only for evaluation, and robot trajectories serve as task-matched references rather than human-pose ground truth. Both trajectory metrics are averaged across tasks, with TATE results reported as mean $\pm$ standard deviation across three fits.

\subsection{Evaluation Results}
\label{sec:evaluation_results}

\begin{figure}[t]
  \centering
  \includegraphics[width=\columnwidth]{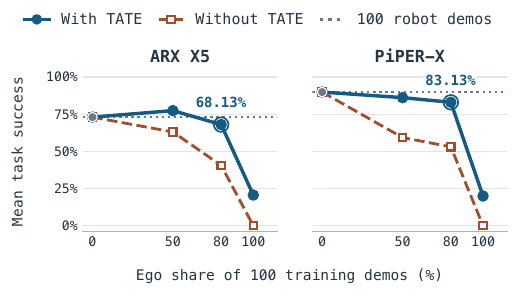}
  \caption{Replacing robot demonstrations under a fixed budget of 100 policy-training demonstrations. Curves show mean success over four tasks; dashed horizontal lines mark the 100-robot baseline on each platform.}
  \label{fig:substitution}
\end{figure}

\noindent\textbf{Demonstration Substitution (RQ1).}\label{sec:results_substitution}
Under a fixed budget of 100 policy-training demonstrations, replacing 50\% of robot demonstrations with TATE-transformed egocentric data achieves an average success rate of 81.88\% across both embodiments, comparable to 81.56\% with 100 robot demonstrations (Fig.~\ref{fig:substitution}, Table~\ref{tab:policy_success}). Even when replacing 80\% of robot demonstrations, TATE achieves 68.13\% and 83.13\% mean success on ARX X5 and PiPER-X, respectively, only 5.00 and 6.88 percentage points (pp) below the corresponding 100-robot baselines. These results demonstrate that transformed egocentric data can substantially reduce reliance on real-robot demonstrations during policy post-training.

\begin{figure}[t]
  \centering
  \includegraphics[width=\columnwidth]{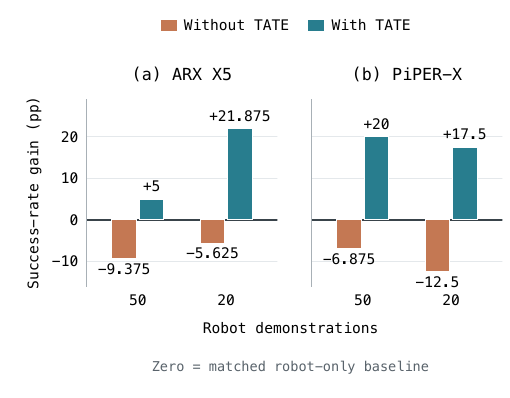}
  \caption{Effect of adding egocentric demonstrations at fixed robot-training counts. Each bar shows the change in four-task mean success relative to robot-only training with the same number of robot demonstrations; zero is the matched robot-only baseline. We add 50 egocentric demonstrations at 50 robot demonstrations and 80 egocentric demonstrations at 20 robot demonstrations.}
  \label{fig:ego_gain}
\end{figure}

% \noindent\textbf{Utility under Limited Robot Data (RQ2).}\label{sec:results_ego_utility}
% At fixed robot-data budgets, adding TATE-transformed egocentric demonstrations improves mean success in all four platform-budget comparisons, whereas adding untransformed ego demonstrations reduces it (Fig.~\ref{fig:ego_gain}). This contrast underscores the importance of adapting reconstructed ego poses to the target robot's workspace and providing accurate action supervision for post-training: without such adaptation, additional ego data can degrade policy performance. With 20 robot demonstrations, transformed ego data yield gains of 17.50 and 21.25\,pp on ARX X5 and PiPER-X, respectively. Both platforms exhibit larger gains with 20 than with 50 robot demonstrations, highlighting the utility of transformed ego data under limited robot-data budgets.

\noindent\textbf{Importance of Egocentric Data Transformation (RQ2).}
At fixed robot-data budgets, incorporating TATE-transformed egocentric demonstrations improves mean policy success in all four platform--budget comparisons, whereas incorporating untransformed egocentric data consistently degrades it (Fig.~\ref{fig:ego_gain}). With only 20 robot demonstrations, adding transformed egocentric data improves mean success by 21.88 and 17.50\,pp on ARX X5 and PiPER-X, respectively. The importance of transformation is further evidenced by ego-only policy training, where TATE achieves mean success
rates of 20.63\% and 20.00\% on the two platforms,
respectively, while untransformed egocentric data yield zero
success on both. In this condition, the 20 teleoperated demonstrations inform the policy only through the fitted transformation.

\begin{table}[t]
  \centering
  \caption{Trajectory discrepancies ($\downarrow$) averaged over four tasks. MMD denotes $10^3\mathrm{MMD}^2$. TATE values are mean $\pm$ standard deviation across three fits; Real--Real is a distribution-level reference.}
  \label{tab:trajectory_evaluation}
  \begingroup
  \small
  \setlength{\tabcolsep}{3pt}
  \begin{tabular}{@{}lrrr@{}}
    \toprule
    Metric & Raw ego & \textbf{With TATE} & Real--Real \\
    \midrule
    \multicolumn{4}{@{}l}{\textit{ARX X5}} \\
    MMD & 901.71 & $\boldsymbol{32.61 \pm 1.28}$ & 21.76 \\
    Position (mm) & 137.01 & $\boldsymbol{20.93 \pm 0.62}$ & -- \\
    Orientation ($^\circ$) & 24.85 & $\boldsymbol{6.67 \pm 0.14}$ & -- \\
    \midrule
    \multicolumn{4}{@{}l}{\textit{PiPER-X}} \\
    MMD & 1303.86 & $\boldsymbol{60.72 \pm 1.06}$ & 22.28 \\
    \bottomrule
  \end{tabular}
  \endgroup
\end{table}

\begin{figure}[t]
  \centering
  \includegraphics[width=\columnwidth]{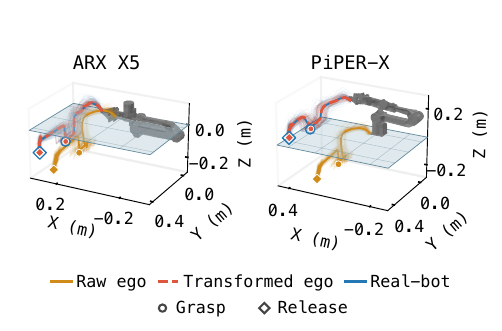}
  \caption{Cube Relocation trajectories for two target embodiments. Untransformed egocentric trajectories (gold), TATE-transformed egocentric trajectories (red), and robot trajectories (blue) illustrate how the shared source data are transformed toward each target robot's trajectory distribution. Circles and diamonds mark grasp and release.}
  \label{fig:transformation_vis}
\end{figure}

\noindent\textbf{Quality of Action Supervision (RQ3).}
To evaluate the quality of transformed action supervision,
we compare egocentric trajectories with task-matched robot
executions on ARX X5.
As shown in Table~\ref{tab:trajectory_evaluation}, TATE
reduces mean positional discrepancy from 137.01 to
20.93\,mm (84.7\%) and orientation discrepancy from
$24.85^\circ$ to $6.67^\circ$ (73.2\%).
These discrepancies arise from both monocular reconstruction
errors and differences in human--robot motions.
By mitigating their combined effects, TATE improves the
compatibility of egocentric trajectories with target-robot motions,
providing more reliable action supervision for policy
post-training.

\noindent\textbf{Cross-Embodiment Reuse (RQ4).}
\label{sec:results_embodiments}
Using the same egocentric recordings collected at the ARX
workstation, TATE reduces pose distribution discrepancies
by 96.4\% on ARX X5 and 95.3\% on PiPER-X, respectively
(Table~\ref{tab:trajectory_evaluation}).
Figure~\ref{fig:transformation_vis} further illustrates how
shared egocentric trajectories are adapted to different target
workspaces through embodiment-specific transformations.
Together with the policy results in
Table~\ref{tab:policy_success}, these findings demonstrate
that the same egocentric recordings can provide effective action
supervision for policy post-training across different
robot embodiments.

% \noindent\textbf{Transformation across Robot Embodiments (RQ3).}\label{sec:results_embodiments}
% TATE reduces mean pose distribution discrepancy by 96.4\% on ARX X5 and 95.3\% on PiPER-X (Table~\ref{tab:trajectory_evaluation}). Figure~\ref{fig:transformation_vis} illustrates how the same source ego trajectories are adapted to different target workspaces. Together with the policy results, these findings support cross-embodiment reuse through target-specific transformations.

% \noindent\textbf{Trajectory-Reference Discrepancy (RQ4).}\label{sec:results_trajectory_reference}
% On ARX X5, TATE reduces mean positional discrepancy by 84.7\% (from 137.01 to 20.93\,mm) and orientation discrepancy by 73.2\% (from $24.85^\circ$ to $6.67^\circ$), as shown in Table~\ref{tab:trajectory_evaluation}. Although ground-truth human poses are unavailable from monocular RGB, the substantial discrepancies between WiLoR-based trajectories and task-matched robot executions highlight the limitations of direct monocular reconstruction for robot action supervision. While these discrepancies also reflect human--robot motion differences, TATE mitigates their combined effects by adapting reconstructed trajectories to the target robot's action space.

%% file: sections/conclusion.tex
\section{Conclusion}
\label{sec:conclusion}
We investigate the utility of low-cost egocentric data for
embodiment-specific policy post-training and propose TATE
to transform reconstructed egocentric trajectories into
target-compatible action supervision using limited unpaired
robot demonstrations.
Experiments on ARX X5 and PiPER-X demonstrate that TATE
improves the quality of action supervision and reduces
reliance on robot demonstrations, replacing 80\% of robot
training demonstrations with less than seven percentage
points of success-rate degradation.
Under fixed robot-data budgets, transformed egocentric data improve
policy performance, whereas untransformed egocentric data degrade it.
Furthermore, TATE enables cross-embodiment reuse of shared egocentric recordings by leveraging robot demonstrations already collected for post-training.

\noindent\textbf{Limitations.}
Our trials randomize initial configurations within the range
covered by the demonstrations. How well the fitted transformation
extrapolates to out-of-distribution layouts remains open.
The scene descriptor depends on accurate first-frame detections.
Occlusion or confusion between similar objects can shift the
estimated box centers and bias the predicted trajectory.
Large viewpoint changes can also alter the normalized image
displacement for the same physical layout.
Finally, phase alignment assumes a consistent sequence of
gripper events. Missed or additional events can shift the
phase boundaries and cause the transformation to compare
different stages of the task.